\documentclass[12pt]{article}
\usepackage[letterpaper, margin=1in]{geometry}
\usepackage{newtxtext,newtxmath}   
\usepackage{amsmath}
\usepackage{authblk}
\usepackage{graphicx}              
\usepackage{xcolor}
\usepackage{subcaption}
\usepackage{siunitx}
\usepackage{overpic}
\usepackage{microtype}
\usepackage{adjustbox}
\usepackage[numbers,round,sort&compress]{natbib}
\makeatletter
\renewcommand{\fnum@figure}{\textbf{Fig.~\thefigure}}
\makeatother

\def\A{\mathcal A}

\title{\bfseries\boldmath Magnetization as a control variable:\\ visual feedback manipulation of \\ soft magnetic structures}
\author[1,4]{Etienne Buehrle}
\author[1]{Mohamed Abou-Taleb}
\author[1]{Ahmed Hafez}
\author[1,5]{Burak Arslan}
\author[2,3$^\dag$]{Michael Muehlebach}
\author[1$*$$^\dag$]{Buse Akta\c{s}}
\affil[1]{Robotic Composites and Compositions Group, Max Planck Institute for Intelligent Systems, Stuttgart, Germany}
\affil[2]{Learning and Dynamical Systems Group, Max Planck Institute for Intelligent Systems, T\"{u}bingen, Germany}
\affil[3]{Vienna University of Economics and Business, Vienna, Austria}
\affil[4]{Karlsruhe Institute of Technology, Karlsruhe, Germany}
\affil[5]{ETH Zurich, Zurich, Switzerland}
\affil[$*$]{Corresponding author. Email: buse.aktas@is.mpg.de}
\affil[$^\dag$]{These authors contributed equally to this work.}
\date{}

\begin{document}

\maketitle
 
\begin{abstract}
Magnetic manipulation enables untethered robots for applications such as microfabrication and minimally invasive medicine. Control of such robots has primarily focused on their position and orientation, using hard magnetic bodies with fixed magnetization. Soft magnetic materials, in contrast, are magnetized by the field itself, making magnetization an overlooked variable that can be set continuously during operation. We use it as an additional degree of freedom, beyond position and orientation, by tuning whether and how strongly magnetic bodies attract or repel each other. Exploiting this is challenging, as the same field magnetizes and moves the bodies. Combining physics-based field inversion with real-time visual feedback, we independently set the magnetization, rotation, and translation of soft magnetic bodies. Redundant coils allow us to decouple field strength, orientation, and gradient. We first use this approach to open and close an untethered gripper while moving it, enabling both human-in-the-loop pick-and-place tasks and automatic control. We further separate, independently move, and reassemble two soft magnetic spheres on demand. Scaled down to \SI{500}{\micro\metre} particles, the controller automatically separates a touching pair and guides each particle into a different branch of a bifurcation. Magnetization thus lets the field set not only where magnetic robots go, but also what they do and how they connect with each other.

\textbf{Summary:} Feedback control of field-induced magnetization lets one magnetic field move, open, separate, and reassemble soft magnetic robots.

\end{abstract}

\begin{figure}
    \input{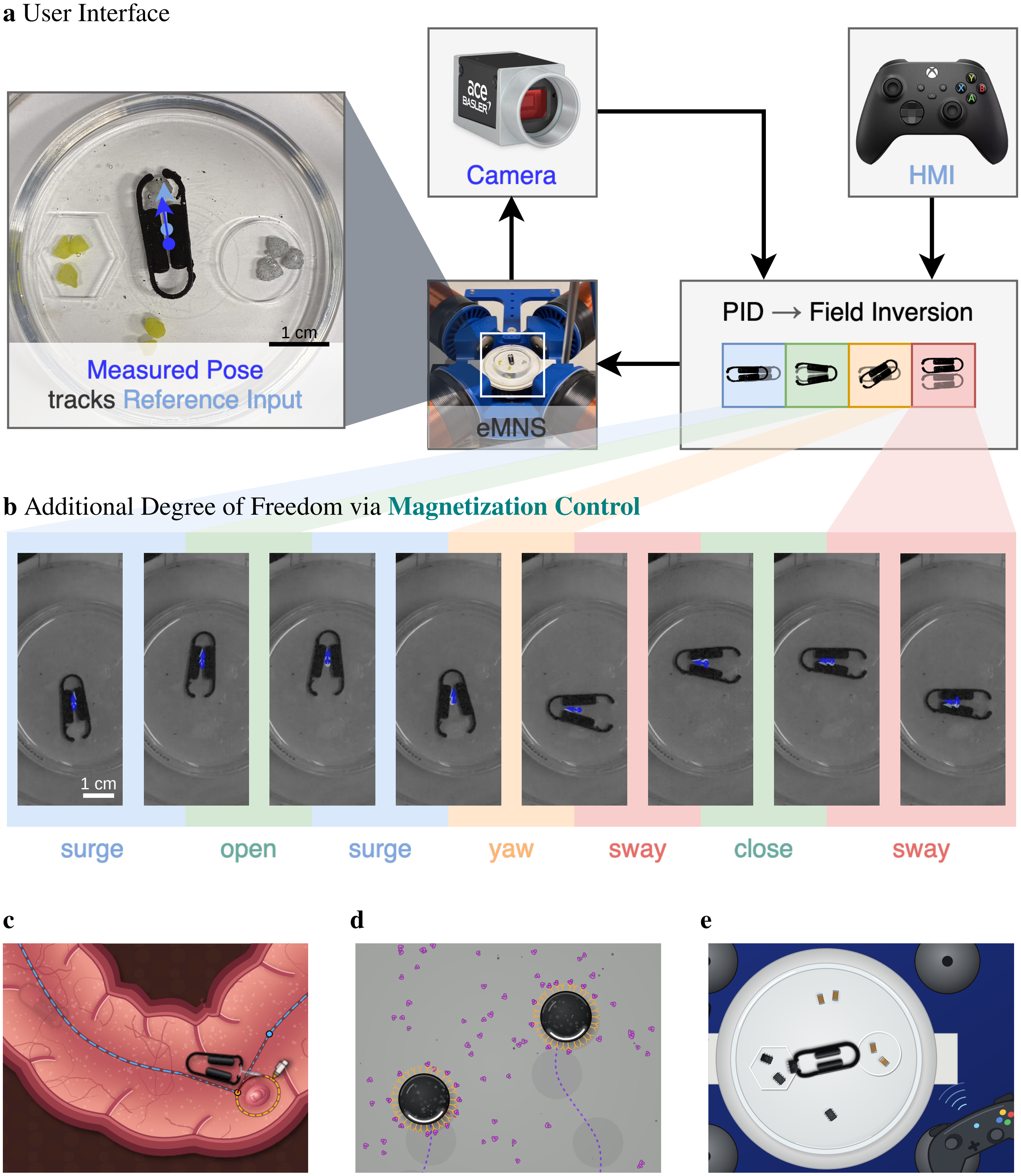}    \caption{\textbf{Magnetization as a control variable for untethered soft magnetic robots.} \textbf{a.} In the control loop, a camera tracks the objects inside the eight-coil electromagnetic navigation system, and a PID controller with  field inversion turns the difference between the measured pose and the reference (from a gamepad or predefined trajectory) into coil currents. \textbf{b.} Magnetization control adds a degree of freedom, allowing the gripper to open and close independently of its translation and rotation (surge, sway, yaw). Potential applications include \textbf{c.} tool actuation decoupled from navigation in minimally invasive surgery, \textbf{d.} multiparticle control for cell sorting, and \textbf{e.} human-in-the-loop microfabrication.}
    \label{fig:overview}
\end{figure}

\section{Introduction}

Magnetic manipulation technologies facilitate the remote control of untethered magnetic robots. Magnetic navigation systems use electromagnetic coils \cite{Lietal2024,Zeetal2022, kummer2010octomag} or permanent magnets attached to robotic arms to generate and control magnetic fields \cite{Zhangetal2025}. The resulting magnetic forces and torques drive functions \cite{Dongetal2022,Hoangetal2019} such as targeted drug delivery \cite{Zhengetal2021nc,Xuetal2024}, biopsy \cite{Yimetal2014, Yeetal2022} and biophysical sensing \cite{Wangetal2023}. These forces and torques depend on two quantities: the applied field and the magnetization of the robot. In most systems, only the first is actively controlled. 

Many of these robots utilize hard magnetic materials such as NdFeB, which are permanently magnetized due to their high coercivity \cite{Songetal2022, Zhangetal2023ieeera}, so their magnetization is fixed by design \cite{kim2019ferromagnetic, alapan2020reprogrammable}. While simplifying control, hard magnets have limitations. For example, magnetic aggregates formed by dipolar interactions are difficult to disassemble in situ. Recent work reprograms magnetization through heat-assisted re-magnetization \cite{alapan2020reprogrammable}, by rearranging magnetic subunits \cite{bao2025real}, or with a coil wound directly around the magnet \cite{ehmke2025design}, but these approaches require a dedicated reprogramming mechanism --- local heating,  tethered actuators, or additional local electromagnetic coils --- in addition to the actuating field. 

Soft magnetic materials, such as iron and ferritic steel, provide a more direct alternative. They have lower magnetic coercivity and thus can be easily magnetized and demagnetized in situ \cite{Abbottetal2007, Wangetal2023nc}, facilitating on-demand assembly, disassembly, and even jamming \cite{aktacs2025jamming}. Moreover, soft magnetic materials are more readily available, cheaper than rare earth metals used in permanent magnets, and can be biocompatible. Most importantly, their magnetization follows the applied field, so it can be tuned during operation rather than fixed by design. 

The key idea of this work is to treat the magnetic moment of the manipulated object(s) as a control variable, resulting in additional degrees of freedom, which we leverage to actuate functions of untethered soft ferromagnetic robots beyond navigation. Specifically, magnetization sets not only how each body responds to the applied field, but also how magnetic bodies interact with one another. Depending on the field orientation relative to the axis joining two soft magnetic bodies, their induced magnetizations make them attract or repel, while the field magnitude modulates this interaction force \cite{cao2014configurations}. Controlling magnetization therefore also controls the interactions between magnetic bodies, which is the basis of the functions demonstrated in this paper (Fig.~\ref{fig:overview}a--b). Much like the tool channel in tethered catheters and endoscopes, magnetization control decouples the actuation of a tool from the motion of the robot. 

The same dependence that enables this new degree of freedom makes soft magnets difficult to control and navigate. The magnetic force $F = \nabla(m \cdot B)$ and torque $\tau = m \times B$ are proportional to the magnetic moment $m$, which for a soft magnet is also proportional to the field $B$. This leads to a system of bilinear equations, in contrast to the system of linear equations in the hard magnetic case \cite{singh2026remote}. Hard magnets experience constant forces in constant field gradients. For soft magnets, constant force application is non-trivial: applying a constant field gradient is no longer sufficient; field magnitudes and gradients must be precisely tuned along the object’s trajectory. Achieving this in an open-loop manner---by pre-computing and globally setting field magnitudes and gradients---is challenging due to model inaccuracies and the complexity of solving nonlinear PDEs. This necessitates feedback control, in which tracking the objects’ position and applying corresponding modifications to the electromagnetic system can enable accurate control.

Closed-loop control in electromagnetic navigation systems (eMNS) has so far focused on the position and pose of a single magnetic body \cite{Francesconetal2025, Taddeseetal2018, keuning2011image, YE2023170268}, and recent work has extended feedback control to multiple agents \cite{Zughaibietal2025}. A common approach has been to pull the object toward the nearest of several coils \cite{keuning2011image}. However, this method couples field direction, magnitude, and gradient: oblong soft magnetic objects rotate unintentionally, the field cannot be varied without changing the force, and all objects in the workspace receive a similar command. Field inversion approaches overcome these shortcomings by modeling the forces and torques experienced by the magnetic object at its precise position, enabling joint computation of desired fields and gradients \cite{singh2026remote, bernardes2026structured}. However, the developed approaches neglect the control of intrinsic properties such as the internal magnetization state.

We therefore use real-time visual feedback to set the magnetization of soft magnetic bodies together with their position and orientation, using nonconvex optimization methods to set field strength, orientation, and gradient independently. We demonstrate this concept first with a magnetically actuated gripper for untethered manipulation without any permanent magnets. The field magnitude sets the opening angle through tuning the repulsion between the jaws, while the field gradient and orientation set the location and pose of the gripper. We also demonstrate how magnetization control can be used to physically separate and join soft ferromagnetic particles, enabling their independent manipulation. Scaled down to \SI{500}{\micro\metre} particles, a size relevant for vascular navigation, the approach separates a touching pair at a bifurcation through repulsion and guides each particle into a different branch.

Since our controller computes the coil currents based on a given reference, the same system supports different modes of operation, with the reference either prescribed beforehand or continually updated during operation. We demonstrate both: human-in-the-loop operation, in which an operator provides the reference via a human-machine interface (HMI) \cite{mattille2024autonomous}, and automatic tracking of predefined trajectories. Human-in-the-loop operation benefits in particular from this approach, since the nonlinear structure of the magnetic field can lead to dynamics too fast for human operators to control directly; the feedback layer handles these dynamics, decoupling the user interface from the physics. 

By actively controlling both quantities that govern magnetic actuation, the applied field and the magnetization of the bodies, this approach expands what untethered magnetic systems can do with a single set of coils: not only move objects, but also reconfigure them and tune their interactions. Potential applications range from tool actuation decoupled from navigation in minimally invasive surgery to multiparticle control for cell sorting and human-in-the-loop microfabrication (Fig. \ref{fig:overview}, c to e).

\section{Results}

We study two configurations with two soft ferromagnetic bodies whose interaction is set by the applied field. In the first, two elongated bodies are connected by a flexible hinge, forming the jaws of an untethered gripper that opens through field-induced repulsion. In the second, two unconnected spherical bodies are controlled independently, and magnetic interactions separate and merge them on demand. 

All experiments are performed in an eight-coil electromagnetic navigation system (OctoMag, MagnebotiX). A high-speed camera (Basler ac640-750), calibrated to the workspace with ArUco reference markers, enables the localization in workspace coordinates. For interactive manipulation tasks, the gamepad acts as a human-machine interface for real-time reference input (Fig.~\ref{fig:overview}a). 

We first demonstrate the fully integrated system on an untethered, human-in-the-loop pick-and-place task. We then examine the gripper in detail, from the magneto-elastic mechanism that sets its opening to automatic tracking of position, orientation, and opening. Finally, we demonstrate the merging and separation of two unconnected spheres, and, scaled down to \SI{500}{\micro\metre}, their automatic separation at a bifurcation.

\subsection{Human-in-the-loop pick and place}

\begin{figure}
    \input{fig4}
    \caption{ \textbf{Human-in-the-loop untethered manipulation} \textbf{a.} An operator sets the gripper's position, orientation, and opening with a game-pad, and the controller tracks this reference. \textbf{b.} The untethered gripper sorts pebbles by color into separate bins. Time traces show the reference and measured position, orientation, and opening angle.}
    \label{fig:humanintheloop}
\end{figure}

The pick and place task consists of sorting pebbles of different colors into separate bins with a soft magnetic gripper, using the four independent degrees of freedom enabled by our system (surge, yaw, sway, open/close). The reference position and orientation, as well as the opening of the gripper are specified by an operator using a conventional gamepad (Fig.~\ref{fig:humanintheloop}a). Because the field and its gradient vary across the workspace, the closed-loop controller uses the measured position of the gripper to compute, via field inversion, coil currents that produce the required conditions at that location: a field gradient that moves the gripper toward the reference position, a field orientation that sets its yaw, and a field magnitude that sets the gripper opening.

The gripper sorts all pebbles successfully (Fig.~\ref{fig:humanintheloop}b and Movie~S1). The controller matches the gripper position to the reference with a mean deviation of \qty{1.7}{\milli\meter} and maximum deviation of \qty{6.8}{\milli\meter}, abstracting away the physics of the eMNS system and creating an intuitive experience for the operator.

\subsection{Magneto-elastic balance sets the opening angle}
\begin{figure}
    \input{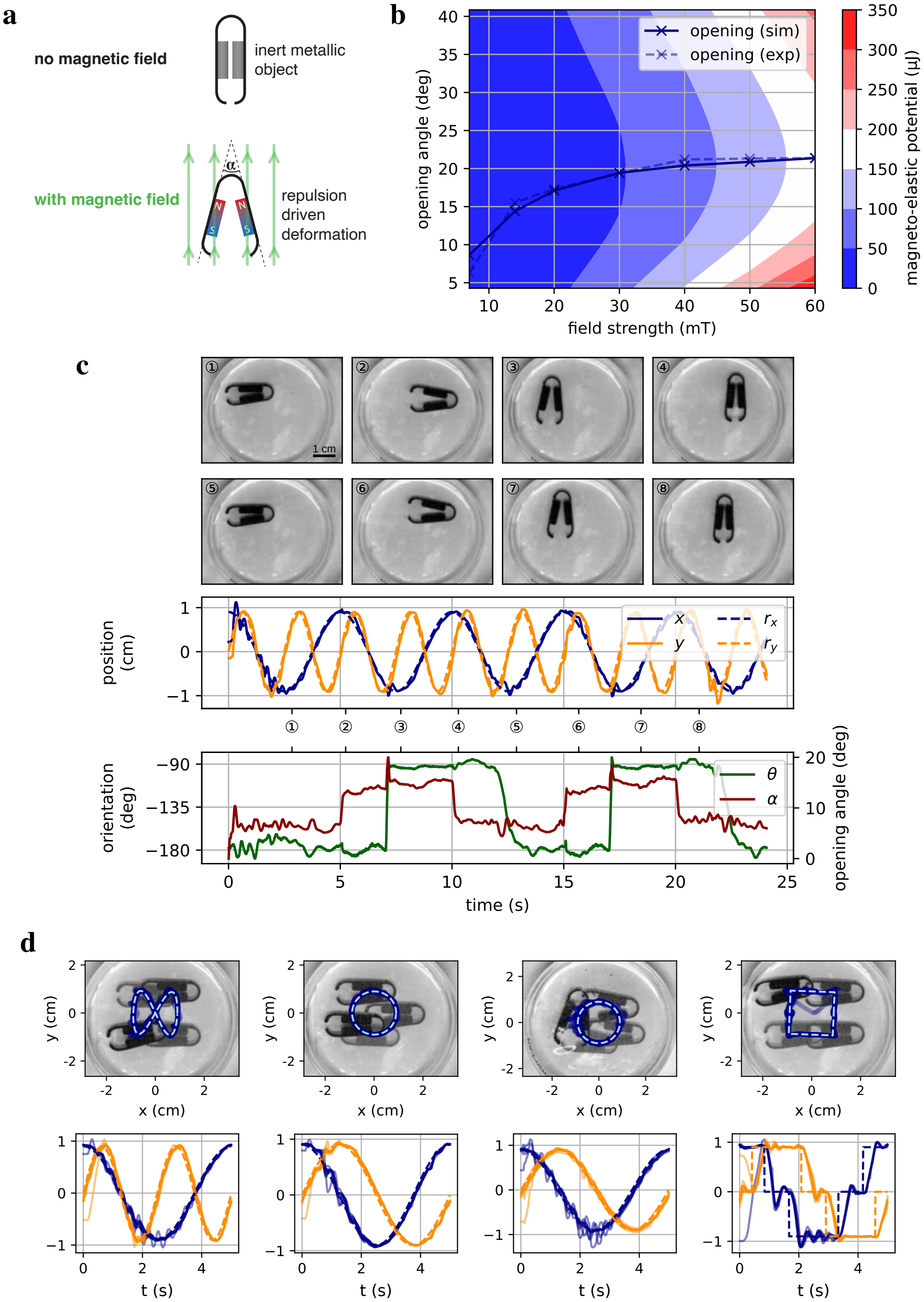}
    \caption{\textbf{Magnetization control makes jaw opening a degree of freedom independent of gripper position and orientation.}  \textbf{a.} While the gripper is an inert piece of metal without an applied magnetic field, an applied field magnetizes both jaws and the induced repulsion opens the gripper by an angle ($\alpha$).  \textbf{b.} Simulated magneto-elastic potential as a function of field strength and opening angle. The simulated equilibrium opening matches experiment. \textbf{c.} Independent control of position, orientation, and opening shown with the gripper tracing an eight with different orientation and opening angles. \textbf{d.} Tracking of a figure eight, a circle, a circle with simultaneous rotation, and set points. Dashed lines are the references in both the snapshots and the plots.}
    \label{fig:tracking}
\end{figure}

The gripper consists of two soft ferromagnetic steel jaws joined by a 3D-printed, flexible hinge. Without an applied field, it is an inert metallic object. When a field is applied along the jaws, both are magnetized with like poles facing each other, and the resulting repulsion opens the gripper (Fig.~\ref{fig:tracking}a). As the field strength increases, the repulsive force increases. At the same time, the magnetic torque aligns each jaw with the magnetic field, which tends to keep the gripper closed, while the hinge resists opening elastically. The opening angle is determined by the balance of these contributions.  We computed the magneto-elastic potential, consisting of the sum of the magnetic interaction between the jaws, their rotational energy in the field, and the elastic energy of the hinge, as a function of the opening angle and field strength, using finite element simulations (Fig.~\ref{fig:tracking}b, Materials and Methods).   

The stable opening angle of the gripper is given by the minimum of this potential. It increases with field strength, and agrees with the experimentally measured opening angle. This provides an additional degree of freedom, enabled by the tunable magnetic interaction, that fixed hard magnetic moments cannot provide.

\subsection{Automatic tracking of position, orientation, and opening} 

We next replace the operator with predefined reference trajectories. The controller tracks position, orientation, and opening simultaneously and independently, as shown for a figure eight traced with varying gripper orientation and opening (Fig.~\ref{fig:tracking}c and Movie~S2). The controller achieves a mean position error of \qty{1.4}{\milli\meter} and a maximum position error of \qty{5.9}{\milli\meter}.

Orientation is set by the field direction. Specifically, a magnetic torque aligns the gripper's long axis with the magnetic field, since it is an oblong soft ferromagnetic object with a principal magnetic axis coinciding with its principal oblong axis. This alignment is unique only up to a rotation of \ang{180}, so an instantaneous reversal of the magnetic field does not necessarily produce a half-turn. 

We further benchmark our physics-based field inversion method by tracking figure eights, circles, and set points of amplitude \qty{9}{\milli\meter} and period \qty{5}{\second} (Fig.~\ref{fig:tracking}d). At constant orientation, the mean and maximum deviations are \qty{1.1}{\milli\meter} and \qty{2.9}{\milli\meter} for the figure eight and \qty{0.9}{\milli\meter} and \qty{2.4}{\milli\meter} for the circle. When the gripper also rotates while tracking a circle, they increase to \qty{1.3}{\milli\meter} and \qty{4}{\milli\meter}. For set points, the controller reaches the new reference with a rise time of \qty{0.1}{\second} and an overshoot of \qty{10}{\percent}. The mean deviation of \qty{3.9}{\milli\meter} is larger, which we attribute to stick-slip effects between the gripper and the carrier, an effect that is more pronounced when the gripper stops. We expect that stick-slip effects could be mitigated by using faster sampling rates for control. Due to the sudden changes of the reference, the maximum deviation in the set point tracking task is \qty{9.4}{\milli\meter}.

\subsection{Magnetization control enables on-demand assembly and disassembly}

\begin{figure}
    \input{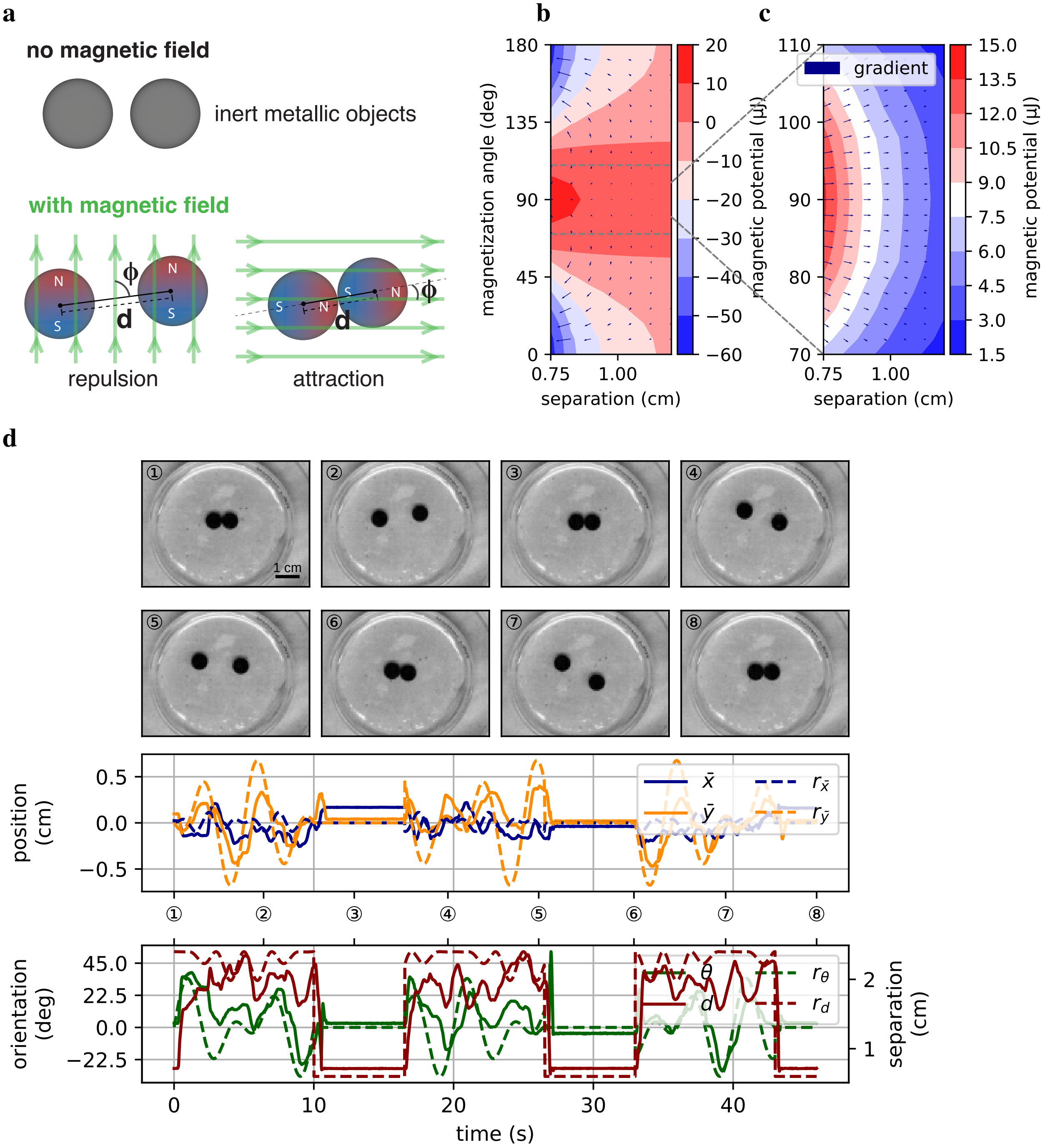}
    \caption{ \textbf{Magnetization induced interactions separate, merge, and independently control two soft magnetic spheres.} \textbf{a.} Without a field, the 7 mm spheres are inert. Once a magnetic field is applied the spheres repel or attract based on the orientation of the field with respect to the line joining the two dipoles ($\phi$). \textbf{b.} Simulated interaction potential as a function of separation $d$ and field angle $\phi$. The clumped states at $0^\circ$ and $180^\circ$ are stable and $90^\circ$ is an unstable saddle \textbf{c.} Close-up shows that the potential gradient points purely toward separation only within a narrow band, requiring precise position feedback. \textbf{d.} Three cycles of separating, moving, and merging shown as snapshots and time traces of mean position, orientation $\theta$ and separation $d$. }
    \label{fig:spheres}
\end{figure}

Magnetization control sets interactions not only within a body, as in the gripper, but also between bodies, allowing them to be assembled and disassembled on demand. Here, we use two soft magnetic spheres, since their isotropic geometry allows them to be magnetized in any direction. As a result, the field sets not only the strength but also the sign of their interaction, unlike the gripper's oblong jaws, whose magnetization is constrained along their long axis. A field perpendicular to the line connecting the centers of the two spheres (separation axis) induces repulsion, while a field parallel to it induces attraction (Fig.~\ref{fig:spheres}a). 

However, repulsion alone does not guarantee separation. Since the spheres are free to move, the pair can instead rotate to align its separation axis with the magnetic field, a lower-energy, clumped configuration. Fig.~\ref{fig:spheres}b shows the magnetic potential, obtained from finite element simulations (Materials and Methods), as a function of the separation distance $d$ and the angle $\phi$ between the magnetic field and the separation axis. The negative gradient of this potential drives the motion of the pair: the component along $d$ corresponds to the force that separates or attracts the spheres, and the component along $\phi$ to the torque that rotates the pair. When the field is aligned with the separation axis, the two collinearly magnetized spheres attract, and the potential increases with distance. When the field is perpendicular to it, the spheres repel, and the potential \emph{decrease}s with separation. The system therefore has two stable basins at zero separation and a field angle of \ang{0} or \ang{180}, where the spheres are clumped along the field direction, and an unstable saddle at \ang{90}, where they repel perpendicular to the applied field.  At exactly \ang{90}, the configuration is symmetric with respect to the field, so the torque on the pair vanishes and the field pushes the spheres apart without rotating them. In the enlargement around \ang{90} (Fig.~\ref{fig:spheres}c), the potential gradient is parallel to the separation axis, indicating a pure separation motion. As Fig.~\ref{fig:spheres}b shows, this region is restricted to a narrow band around the perpendicular direction, underlining the need for feedback for precise actuation of the separating mode.

Visual feedback enables directional remagnetization with respect to the measured separation axis, which can be combined with independent position control of each sphere once they are separated. Fig.~\ref{fig:spheres}d and Movie~S2 show this full cycle of disassembly, independent motion and reassembly. In a first phase, a field is applied orthogonally to the separation axis, leading to parallel magnetization and thus separation of the two spheres. Once the spheres are sufficiently separated, the field gradients can be controlled locally to achieve independent motion of the two particles. Because the field is continuous, the possible field and gradient configurations at different points in the workspace are restricted, leading to losses in the range of achievable motions when controlling multiple objects with a given number of coils. Finally, the particles are joined again by applying a field parallel to the separation axis, leading to a collinear magnetization with opposing poles attracting each other. After demagnetizing the spheres with an alternating field of decaying amplitude along their separation axis (similar to the demagnetization protocol outlined in the next section and in Fig.~\ref{fig:bifurcation}c), we apply a perpendicular field to separate the particles again. Fig.~\ref{fig:spheres}d shows three repetitions of this procedure.

The controller achieves a per-particle mean position error of \qty{3.8}{\milli\meter} and maximum position error of \qty{16}{\milli\meter}. The mean orientation error between the reference and the particles is \ang{7.7}, with a maximum error of \ang{53}. The mean error between the measured and reference separation distance is \qty{2.7}{\milli\meter}, with a maximum error of \qty{16.8}{\milli\meter}.

\subsection{Navigation of biologically relevant scale particles through bifurcations}

Magnetically actuated particles are promising tools for minimally invasive medicine such as targeted drug delivery, where an agent must reach a specific site of interest by traveling through the vasculature. Magnetic particles attract one another and respond identically to a shared field, so magnetic particles typically travel in a cluster. Many interventions, however, require delivery to several vascular territories at once: multifocal tumors, lesions with multiple feeding arteries, or thrombi in more than one branch~\cite{swarm}. Splitting a pair or a cluster at a bifurcation therefore turns one injection into several independent targets without catheterizing each branch as illustrated in Fig.~\ref{fig:bifurcation}a. Navigating untethered particles in-vivo requires real-time monitoring together with closed-loop or autonomous control that can navigate and trigger specific tasks~\cite{doi:10.1126/scirobotics.aej7050}. This includes decisions such as steering through bifurcations and distributing to different targets. We take a step in this direction and demonstrate fully automatic, closed-loop separation of a touching pair of \SI{500}{\micro\metre} particles, a size compatible with a wide range of porcine and human blood vessels, and the guidance of each particle into a different branch of a bifurcation. The particles are tracked optically in an open-top channel; operation in-vivo would require a clinical imaging modality.

\begin{figure}
    \input{fig5}
\end{figure}

The magnetic gradient force and the weight of a particle of radius $a$ scale with its volume, $\propto a^{3}$. The magnetic repulsion between two touching particles scales with $\propto a^{2}$, since the dipole moments grow as $a^{3}$, while the force decreases with the fourth power of the center distance $2a$. Surface forces scale as $\propto a$. As the particles get smaller, the volume forces decrease the fastest, and interparticle forces dominate. In addition, a globally applied field gradient pulls two touching particles at almost the same point, so the differential pull that could separate them is small. At this scale, the repulsion between the particles becomes even more essential for separation.

The complete sequence is shown in Fig.~\ref{fig:bifurcation}b, together with the corresponding frames of a representative run (Movie S3). (i) The pair is guided towards the bifurcation with a field gradient. (ii) A field along the pair, alternating at \SI{4}{\hertz} and decaying linearly from \SI{30}{\milli\tesla} to zero over \SI{5}{\second}, removes the remanent magnetization (Fig.~\ref{fig:bifurcation}c). (iii) An \SI{8}{\milli\tesla} field along the line between the two targets aligns the pair with that line; the controller proceeds once the pair is within an empirically set window of \ang{12} of it. (iv) A transverse alternating field is applied, starting at \SI{8}{\milli\tesla} and increasing at \SI{5}{\milli\tesla\per\second}, until the surface-to-surface gap exceeds \SI{0.1}{\milli\metre} for eight consecutive frames; if the pair leaves the angular window, the controller returns to step iii. (v) Once separated, each particle is pulled toward its own target by the field gradient, while a \SI{30}{\milli\tesla} field across the pair keeps the particles repelling. (vi) Finally, both particles receive the same pull along the channel into the daughter branches (\SI{12}{\milli\tesla}, at most \SI{8}{\ampere} per coil). All steps run in a closed loop on the camera images. In every frame both particles are located, the current step is evaluated, and the eight coil currents are solved for.

The critical step is the initial separation (iv). As shown in Fig.~\ref{fig:spheres}b, any angular error between the field and the touching pair produces a torque that rotates the pair toward the field direction, instead of pushing them apart. The loop delay amplifies this effect significantly. Within one control cycle (about \SI{10}{\milli\second}), the camera frame is processed, the pair angle is computed and the coil currents are updated. By the time the field is applied the pair has turned further, so the field is no longer perpendicular to it. Therefore, separation requires keeping the pair close to torque-free, or at least within an angular window in which a repelling force can still be applied.

To overcome this challenge, we modify the repulsion field from the previous section. Instead of a constant field, we apply a field perpendicular to the pair's separation axis whose sign alternates at \SI{10}{\hertz} while its magnitude ramps up (Fig.~\ref{fig:bifurcation}d). The repulsion and the torque from the induced moments both scale with the square of the field, so alternating the signs leaves them unchanged. We hypothesize that alternating the sign suppresses rotation driven by remanent or hysteretic magnetization, whose torque does reverse with the field. 

Fig.~\ref{fig:bifurcation}e shows the gap between the particles during the run. The gap stays at zero during alignment and the alternating ramp, opens abruptly when the particles separate at $t=\SI{10.7}{\second}$, and keeps growing while each particle is pulled toward its own target, so that both particles enter their respective branches.


\section{Discussion}
This work establishes magnetization as a control variable for untethered soft magnetic robots. Soft magnetic bodies offer this degree of freedom intrinsically due to their field-dependent magnetization. However, exploiting magnetization control in untethered applications is challenging: the induced magnetic moment makes force and torque bilinear in the field and its gradient, and the resulting dynamics are difficult to control in open loop. By combining physics-based field inversion with real-time visual feedback through an optimization-based control policy, we independently control the magnetization of soft magnetic bodies, together with their position and orientation.

Controlling magnetization sets interactions both within and between magnetic bodies, enabling an additional degree of freedom that is not available with hard magnets, whose fixed magnetic moments can at most be switched, not continuously tuned, by the field. While magnetic manipulation has largely relied on globally applied forces and torques, interactions between magnetic components have been used less often, for example to actuate grippers \cite{diller2014three}, reconfigure modular robots \cite{miyashita2013two,oyono2026design}, or organize microrobot swarms \cite{yigit2019programmable}. Differences between bodies have also been used to actuate them differently with the same applied magnetic field \cite{diller2013independent}. In these approaches, the desired behavior is programmed into the bodies and triggered in open loop. 

Here, two identical bodies interact as set by a closed-loop controller, based on their measured configuration, while their motion is controlled simultaneously. Within a body with elastic components alongside soft magnetic elements, the field magnitude sets the deformation, actuating a tool function independently of the robot's motion, as demonstrated with the gripper. The field orientation determines whether the bodies attract or repel, allowing an aggregate to be disassembled, its parts moved independently, and then reassembled on demand, as demonstrated with the two soft magnetic spheres.

The vision system is markerless and only requires segmenting the bodies from the background; it is therefore not tied to a specific imaging setup. The same approach could operate on microscope images, and could therefore be scaled down to applications such as cell sorting and microfabrication. Our approach translates to other imaging modalities such as fluoroscopy, ultrasound, or optoacoustic imaging, enabling operation in opaque environments without optical access. Modalities with lower frame rates or contrast than the high-speed camera used here would reduce the achievable control bandwidth; its effect on control performance remains to be tested. Previously reported results indicate that performance is robust to small changes in control bandwidth \cite{zughaibi2026expanding}. 

The current implementation has limitations that point to directions for future work. Experiments were performed in the centimeter-scale workspace of the OctoMag; electromagnetic navigation systems such as the Navion \cite{gervasoni2024human} could extend the approach to larger and clinically relevant workspaces. Their different number and arrangement of coils, however, change the field geometry and the degrees of freedom available at a given point. Hence, the system-specific achievable combinations of field strength, orientation, and gradient changes would impact control performance. Moreover, since the field is continuous, the fields and gradients at nearby points are coupled, which limits the precision and number of bodies that can be controlled independently with a given number of coils. Additional coils and different coil placements would relax this coupling, enabling finer multipoint control and larger numbers of bodies. 

The soft magnetic composites used here are not ideal: they retain a small remanent magnetization and respond with hysteresis, which we currently remove with a demagnetization step before separation. The magnetization of a body therefore depends not only on the present field, but also on its history and on how the body moves and rotates within the field. Modeling this history-dependent magnetization during motion, and exploiting it rather than suppressing it, is an interesting direction for future work. It could, for example, explain why the alternating field stabilizes separation at the bifurcation.

Beyond the two configurations studied here, the shape of magnetic bodies determines which interactions can be controlled. The gripper's oblong jaws and the spheres represent two extremes: elongated bodies align with the field, gaining direct control of orientation at the cost of a magnetization constrained along their long axis, while isotropic spheres can be magnetized in any direction, gaining control over the sign of their interaction at the cost of orientation control. Between these extremes lies a largely unexplored design space. Magnetic composites with multiple, preprogrammable easy axes \cite{aktacs2025jamming} offer a way forward. A gripper whose easy axes point across the gap between its jaws, for example, would be closed by attraction rather than opened by repulsion, while jaws containing isotropic spheres would gain control over the sign of their interaction but lose control of their orientation. Each design shifts the balance between orientation control and interaction control, and mapping these trade-offs would guide the design of soft magnetic robots with tailored functions. 

Future work could also explore model-free control synthesis methods such as reinforcement learning, adaptive control and auto-tuning methods, allowing to identify controller parameters automatically. Other avenues include distributed control approaches for systems with many interacting elements, such as ferrofluid droplets, which have been proposed for the realization of microrobots \cite{fan2020reconfigurable}.

By treating magnetization as a control variable, soft magnetic bodies become not only objects to be moved, but building blocks whose function and connections are set by the applied field. 

\section{Materials and methods}

\subsection{Experimental setup}
All experiments were performed in an eight-coil electromagnetic navigation system (OctoMag, MagnebotiX). All objects were submerged in glycerol to damp their motion. The workspace was imaged from above by a high-speed monochrome camera (Basler ac640-750). Reference inputs for interactive tasks were given with a gamepad (DualSense Wireless Controller, Sony Interactive Entertainment). 

\subsection{Fabrication}
\paragraph{Gripper.} The gripper body was 3D printed from foaming thermoplastic polyurethane as a single part, with two jaws connected by a flexible hinge at the apex. A steel rod (\SI{3}{\milli\metre} diameter, \SI{10}{\milli\metre} length) was glued to each jaw, providing the soft ferromagnetic elements.

\paragraph{Spheres and particles.} The centimeter-scale experiments used two steel spheres (\SI{7}{\milli\metre} diameter), painted black to reduce reflections from the steel surface. The bifurcation experiments used \SI{500}{\micro\metre} steel particles.

\paragraph{Bifurcation channel.} The open-top channel with a single bifurcation was 3D printed from PETG, with a channel depth of \SI{2.5}{\milli\metre}.

\subsection{Magnetic force and torque on soft magnetic bodies}\label{sec:magnetic-force}
For a ferromagnet with moment $m$, the magnetic force $F \propto \nabla (m \cdot B)$ is proportional to the gradient of the magnetic potential, given by the scalar product of the magnetic moment and the magnetic field. For a soft ferromagnet, the magnetic moment $m = \chi B$ is induced by the field via the susceptibility matrix $\chi$, so that: $F \propto \nabla (B^\top \chi B).$

The magnetic torque aligns the magnetic moment with the field, so $m$ may be considered to be collinear with $B$. Therefore, the magnetic force is proportional to the gradient of the squared field norm $F \propto \nabla (B^\top B)$.

The magnetic torque $\tau \propto m \times B$ is proportional to the cross product of the magnetic moment and the magnetic field. Thus, a magnet will experience a rotating torque that will tend to align its magnetic moment with the external magnetic field.

For a soft ferromagnet with $m = \chi B$, the magnetic moment additionally depends on the symmetric, positive semidefinite susceptibility matrix $\chi$. If the susceptibility matrix has a principal eigenvector with a pronounced eigenvalue (principal magnetic axis), it will tend to amplify the magnetic field along the direction of the principal eigenvector more than in the direction perpendicular to the principal eigenvector. Thus, the magnetic moment will tend to point in the direction of the principal magnetic axis, which will, in turn, get aligned with the direction of the magnetic field by the magnetic torque. As a result, the principal magnetic axis of the object will be aligned with the magnetic field.

\subsection{Control Architecture}
The overall control architecture adopts a feedback linearization approach, as shown in Fig.~\ref{fig:overview}a. Based on the detected object position and the desired object pose, corrective force and torque commands are generated by a PID controller and subsequently translated to current commands for the eight eMNS coils via a physics-based field inversion method. This enables tracking reference trajectories by varying the desired reference position. We tune the PID controller independently for each object, and each axis of the eMNS workspace using the Ziegler-Nichols method \cite{ziegler1942optimum}.

The proportional term generates a direct proportional response, influencing the tracking stiffness. The integral term accumulates the error between the measured position and the reference, leading to increasing corrective action when the position lags the reference, resulting in positional accuracy.

\subsection{Pose Estimation}
Object positions are measured using a vision system that is calibrated to the workspace of the eMNS device using position-referenced ArUco markers. We perform value thresholding in the monochrome camera image to segment the manipulated object. We subsequently estimate the object pose via principal component analysis \cite{pearson1901liii}, with the center of mass given by the empirical mean, and the principal axis by the principal eigenvector of the empirical covariance matrix of the segmented pixel positions. In the case of multiple particles, we perform one pass of expectation maximization \cite{dempster1977maximum} to fit two centroids to the segmented pixel distribution. The vision system is executed on the GPU \cite{jax2018github}, with a latency of under \SI{1}{\milli\second}.

\subsection{Field Inversion}
Given the detected position, as well as a desired force and torque command, we seek to find corresponding control commands for the coils of the eMNS device.

The physics-based field inversion approach leverages the fact that the fields and field gradients in the workspace superpose in proportion to the coil currents. Following existing work \cite{Zughaibietal2025}, we minimize the quadratic deviation of the field and force from their targets; the torque is set through the orientation of the target field.

In contrast to the hard magnetic case, the soft ferromagnetic force \eqref{eq:finv-force} is bilinear in the field strength and field gradient due to the dependence of the magnetic moment on the magnetic field. The resulting optimization problem is therefore a nonconvex quadratically constrained quadratic program, which we solve online using local optimization methods.

The field strength and field gradient at a given point $p$ are linear superpositions of the coil field geometry $\A(p)$ and field gradient geometry $\A(p)$, weighted by the coil currents $I$, which are the optimization variables. The model accommodates affine offsets $b_0$ and $g_0$ for the field strength and field gradient, respectively. We seek to match a given target field $B_0$ and target force $F_0$ by minimizing the squared error norm. The remaining constraints are given by the magnetic force equation, as well as Maxwell's equations \cite{jackson2021classical}. As a secondary objective with regularizer weight $\beta$, we follow the least squares approach and minimize the squared norm of the coil currents, reducing power consumption. 

\begin{subequations}
\begin{align}
    \underset{B, \nabla B, \nabla\|B\|_\chi^2, I}{\text{minimize}} \quad& \left\|B - B_0\right\|_2^2 + \left\| \nabla\|B\|_\chi^2-F_0 \right\|_2^2 + \beta\left\|I\right\|_2^2 \label{eq:finv-obj} \\
    \text{subject to} \quad& B = \A(p)I + b_0 \\
    & \nabla B = (\nabla\A)(p)I + g_0 \\
    & \nabla\|B\|_\chi^2 = {2(\nabla B)^\top\chi B} \label{eq:finv-force} \\
    & \nabla\cdot B = 0 \\
    & \nabla\times B = 0
\end{align}
\end{subequations}

The same approach can be extended to the case of multiple objects by specifying desired fields and gradients at multiple points in the workspace, leading to multiple simultaneous field inversion problems subject to consensus constraints in the coil currents.

\subsection{Finite element simulations}
Finite element simulations (COMSOL Multiphysics v 6.2) were used to model the gripper opening when a magnetic field is applied (Fig.~\ref{fig:tracking}b). The simulations estimate the magnetic dipole interaction and rotational potential energy of the rods as well as the elastic potential energy stored within the gripper body.

The first step is to estimate the magnetic dipole interaction potential energy between the two steel rods affixed to the jaws of the gripper. The model geometry consists of  two steel rods (\qty{3}{\milli\meter} diameter, \qty{10}{\milli\meter} height) located at the center of a cylindrical air domain (\qty{600}{\milli\meter} in diameter and height). A constant magnetic flux density boundary condition applied at the two opposite edges of the cylinder approximates the external magnetic field applied with the OctoMag. We then rotate the two steel rods in opposite directions about the apex of the gripper during a parameter sweep. At each opening angle $\alpha$ from 0 to $140^\circ$, the magnetic interaction force between the two rods is estimated using the built-in force calculation node, based on the integration of the Maxwell stress tensor at the boundaries of the rods. Integrating this force over the separation distance between the rods $s$ using the trapezoidal rule yields the magnetic potential energy between the rods.
\begin{equation}
     E_m(x)=\int_{s(\alpha=140^\circ)}^{s(\alpha=x)}F_m   ds
\end{equation}

These simulations were repeated at different magnetic flux density values from 7 to 60 mT to obtain the potential energy at different magnetic field intensities. 

The next step is to estimate the rotational potential energy exerted by the rods as they rotate to align their long axes with the applied field direction. At each opening angle $\alpha$, we estimate the magnetic moment of the rods $m$ by integrating the magnetization over the volume of each rod. The resulting torque $\tau_z$ is thus:
\begin{equation}    \tau_z=m\times B
\end{equation}
Finally, the rotational potential energy is obtained by integrating the torque values over the opening angle $\alpha$:
\begin{equation}
E_r(x)=\int_{\alpha=0^\circ}^{\alpha=x}\tau_z   d\alpha
\end{equation}

The last step is to estimate the elastic potential energy stored in the gripper $E_E$. In this set of simulations, we first construct a digital twin of the gripper including the steel rods in COMSOL. The mechanical response of the gripper is modeled with a five-parameter Mooney-Rivlin hyper-elastic model \cite{Martin-Sosa2025-py}, where the model parameters were obtained from the  experimental stress-stretch curve of a foamy TPU specimen, following the ASTM 638 standard. In the simulations, the gripper was subject to a fixed constraint boundary condition at its apex. We use a parametric sweep to apply different body loads to the steel rods, and measure the corresponding gripper opening angle and the elastic potential energy. 

Finally, the total potential energy at each field strength and opening angle was obtained by adding the different energy contributions:
\begin{equation}
     E_{total}=E_m+E_E+2E_r
\end{equation}

Finite element simulations were also used to estimate the magnetic repulsion energy between two spheres at different field orientations $\phi$ and separation distances $s$ (Fig.~\ref{fig:spheres}b). In these simulations, two steel spheres (\qty{7}{\milli\meter} diameter) are placed at the center of a cylindrical air domain (\qty{600}{\milli\meter} in diameter and height) with a constant magnetic flux density boundary condition applied at the opposite edges. We then use a parametric sweep to vary the separation distance between the spheres $s$ and the field orientation $\phi$. The magnetic interaction potential energy between the spheres was estimated in two ways: 1) indirectly by numerically integrating the magnetic force between the spheres over the separation distance $s$ and 2) directly by integrating the magnetic energy density over the simulation domain. The two methods yielded comparable results. 

\subsection{Use of AI assisted tools}
Claude (Anthropic; model Claude Opus 5.5, accessed via claude.ai in December 2026) was used as an aid for language editing and LaTeX formatting of the manuscript. Prompts consisted of the authors' own draft text together with requests to correct grammar, improve clarity and conciseness, check consistency of terminology, units, and figure references, and fix LaTeX formatting (for example, "Untangle this paragraph" or "Show the changes in bold"). All suggestions were reviewed, edited, and accepted or rejected by the authors. Claude was also used to help write parts of the experimental software, such as the graphical user interface; all code was reviewed and tested by the authors. AI tools were also used to brainstorm visual concepts for the illustrations in Fig. 1c–e and Fig. 5a, using prompts that described the intended scene (for example, a magnetic gripper operating inside the gastrointestinal tract); the final illustrations were drawn by the authors. AI tools were not used to generate data, analyses, or the final figures.

\bibliography{main}
\bibliographystyle{unsrtnat}

\section*{Acknowledgments}
The authors would like to thank Jasan Zughaibi, Eberhard G\"{o}ring, and members of the Robotic Composites and Compositions Research Group for helpful discussions, and Rohit Kishor Patil for measuring the mechanical properties of the TPU used in the finite element model. The authors used an AI language model (Claude, Anthropic) to assist with language editing, LaTeX formatting, parts of the experimental software, and brainstorming illustration concepts (see Materials and Methods). All content was written, reviewed, and verified by the authors, who take full responsibility for the manuscript.

\subsection*{Funding}
This work was supported by the Max Planck Institute for Intelligent Systems through the Grassroots 2026 project ``Adaptive Magnetization Control with Real-Time Visual Feedback for Magnetic Microrobots'' (B.Ak., A.H., M.M.).

\subsection*{Author Contributions}
Conceptualization: E.B., A.H., M.M., B.Ak. Methodology: E.B., M.A.-T., B.Ar. Software: E.B., M.A.-T., B.Ar. Investigation: E.B., A.H., B.Ar. Formal analysis: E.B., A.H., B.Ar. Resources: E.B., A.H., B.Ar. Data curation: E.B., B.Ar. Visualization: E.B., A.H., B.Ar., B.Ak. Supervision: M.M., B.Ak. Project administration: B.Ak. Funding acquisition: A.H., M.M., B.Ak. Writing -- original draft: E.B., A.H., B.Ar. Writing -- review \& editing: E.B., M.A.-T., A.H., B.Ar., M.M., B.Ak.	

\subsection*{Competing Interests}
The authors declare that they have no competing interests.

\subsection*{Data, Code and Materials Availability}
All data needed to evaluate the conclusions in the paper are present in the paper and/or the Supplementary Materials.

\section*{Supplementary Materials}
\paragraph{Movie S1. Human-in-the-loop untethered manipulation.}
An operator uses a gamepad to set the position, orientation, and opening of the untethered gripper, which picks up pebbles and sorts them into bins by color (Fig.~2).

\paragraph{Movie S2. Tracking control of a gripper and two separate particles.}
The controller tracks reference trajectories with the gripper (Fig.~3) and separates, independently moves, and reassembles two soft magnetic spheres (Fig.~4).

\paragraph{Movie S3. Automatic separation at a bifurcation.}
Two touching \SI{500}{\micro\metre} particles are separated and guided into different branches of a bifurcation (Fig.~5).
\end{document}